\documentclass[12pt]{article}

\usepackage[margin=1in]{geometry}
\usepackage[T1]{fontenc}
\usepackage[utf8]{inputenc}
\usepackage{lmodern}
\usepackage{amsmath,amssymb,amsthm}
\usepackage{setspace}
\usepackage{booktabs}
\usepackage{tabularx}
\usepackage{array}
\usepackage{enumitem}
\usepackage{caption}
\usepackage{tikz}
\usetikzlibrary{arrows.meta,positioning,calc,fit}
\usepackage[round,authoryear]{natbib}
\usepackage[colorlinks=true,linkcolor=blue!50!black,citecolor=blue!50!black,urlcolor=blue!50!black]{hyperref}

\newcommand{\E}{\mathbb{E}}
\newcommand{\cX}{\mathcal{X}}
\newcommand{\cA}{\mathcal{A}}

\newcommand{\tX}{\widetilde{X}}
\newcommand{\tA}{\widetilde{A}}
\newcommand{\tO}{\widetilde{O}}

\title{Personalization in the Age of Large Models}

\newcommand{\authoremail}[1]{\href{mailto:#1}{\nolinkurl{#1}}}

\title{Personalization in the Age of Large Models%
\thanks{This paper is based on a workshop at the 2026 Choice Symposium. Omid Rafieian and Yuyan Wang (listed alphabetically) co-organized the workshop and led the writing of the manuscript. All other authors contributed to editing of the manuscript and are listed alphabetically.}}

\author{%
Omid Rafieian\thanks{Equal contribution.}, Yuyan Wang\footnotemark[2], Asim Ansari, Eva Ascarza,\\
Ta-Wei (David) Huang, Xiao Liu, Adith Swaminathan,\\
Michel Wedel, Haifeng Xu, Mingzhang Yin,\\
Hema Yoganarasimhan, Juanjuan Zhang, Walter Zhang, Yuting Zhu%
\thanks{Affiliations and email addresses:
Omid Rafieian, Cornell Tech and SC Johnson College of Business,
Cornell University (\authoremail{or83@cornell.edu});
Yuyan Wang, Stanford Graduate School of Business
(\authoremail{yuyanw@stanford.edu});
Asim Ansari, Columbia Business School
(\authoremail{maa48@gsb.columbia.edu});
Eva Ascarza, NYU Stern School of Business
(\authoremail{eascarza@stern.nyu.edu});
Ta-Wei (David) Huang, National University of Singapore
(\authoremail{thuang@nus.edu.sg});
Xiao Liu, NYU Stern School of Business
(\authoremail{xl23@stern.nyu.edu});
Adith Swaminathan, Netflix
(\authoremail{aswaminathan@netflix.com});
Michel Wedel, Robert H. Smith School of Business,
University of Maryland (\authoremail{mwedel@umd.edu});
Haifeng Xu, University of Chicago
(\authoremail{haifengxu@uchicago.edu});
Mingzhang Yin, Warrington College of Business,
University of Florida (\authoremail{mingzhang.yin@warrington.ufl.edu});
Hema Yoganarasimhan, Foster School of Business,
University of Washington (\authoremail{hemay@uw.edu});
Juanjuan Zhang, MIT Sloan School of Management
(\authoremail{jjzhang@mit.edu});
Walter Zhang, The Wharton School, University of Pennsylvania
(\authoremail{wwz@wharton.upenn.edu});
Yuting Zhu, National University of Singapore
(\authoremail{y.zhu@nus.edu.sg}).}}

\date{}

\date{}

\begin{document}
\maketitle

\begin{abstract}
\noindent Large language models and other foundation models are fundamentally changing personalization. Consumers can express their preferences and needs in natural language, planners can generate personalized content rather than select from predefined alternatives, and AI agents can act on behalf of consumers and planners. In this paper, we develop a dynamic formulation of personalization that nests the classic problem of personalization and formally incorporates the personal AI agents as intermediaries between the planner and the individual. Building on this formulation, we examine how the key ingredients of personalization have evolved, what opportunities and challenges these developments create, and which fundamental aspects of the problem remain unchanged. Finally, we discuss the implications for firms, consumers, and policymakers and identify promising directions for future research.

\end{abstract}

\newpage

\section{Introduction}
\label{sec:intro}

Personalization has long been a central objective of marketing research and practice \citep{rossi1996value,ansari2000internet,zhang2009effectiveness}. With advances in machine learning, personalization has become an integral part of the digital economy, with widespread applications in advertising, content recommendation, and other marketing domains. Across these applications, the personalization problem has traditionally been characterized by a set of well-defined ingredients: A planner observes a vector of covariates describing an individual, selects an action from a finite set of alternatives, and observes a scalar outcome, such as a click or a purchase. The methods reviewed in \citet{rafieian2023ai} take these ingredients as given and focus on learning a mapping from individual covariates to actions that maximizes an objective of interest to the firm.

Large language models (LLMs) and other foundation models fundamentally change each of these ingredients. Consumers can now express their preferences and needs in natural language, the planner can respond by generating novel content, and the consumer's response serves both as the outcome of the planner's current action and as context for subsequent decisions. Moreover, the entity interacting with the planner need no longer be the consumer herself, but rather can be an AI agent acting on their behalf. The marketing literature anticipated this possibility more than two decades ago; for example,  \citet{west1999agents} envisioned electronic agents that learn consumers' preferences and act on their behalf. Recent advances in foundation models have brought this vision closer to reality.

In this work, we examine what has and has not changed in the personalization problem and what these changes imply for firms, consumers, and policymakers. Building on existing reviews of classical personalization \citep{rafieian2023ai,lemmens2026personalization} and LLM-based personalization \citep{zhang2025personalization}, we develop a formulation that connects the evolving personalization problem to its classical counterpart and clarifies what is new and what remains unsolved. Our goal is not to provide a comprehensive overview of the emerging tools for personalization, but to provide a framework that serves as a basis to structure thought about the evolution of the personalization problem and identify promising directions for future research.

\section{The Personalization Problem}
\label{sec:definition}

\subsection{Setup and Objective}
\label{sec:setup}
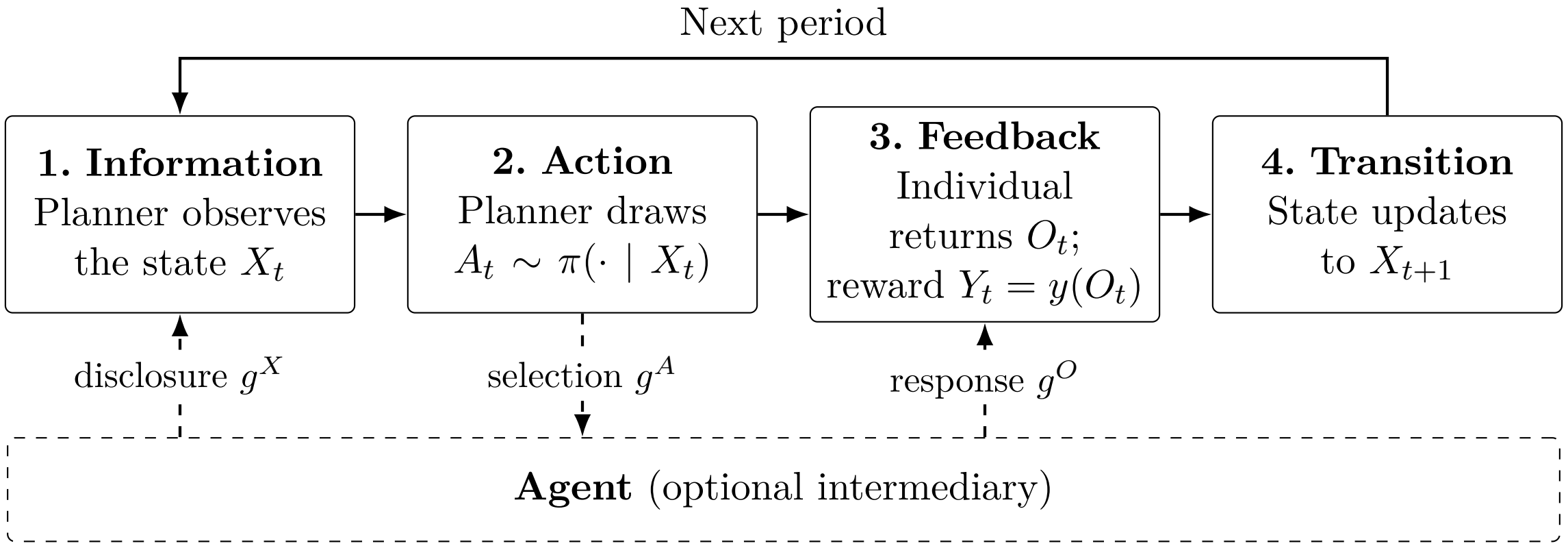
\begin{figure}[t]
\centering
\begin{tikzpicture}[
  box/.style={draw, rounded corners=2pt, align=center, text width=3.1cm, minimum height=1.9cm, font=\small},
  agent/.style={draw, dashed, rounded corners=2pt, align=center, minimum width=15.0cm, minimum height=1.0cm, font=\small},
  arr/.style={-{Latex[length=2.2mm]}, thick},
  lab/.style={font=\footnotesize, fill=white, inner sep=1.5pt},
  node distance=0.5cm
]
\node[box] (x) {\textbf{1.\ Information}\\ Planner observes\\ the state $X_t$};
\node[box, right=of x] (a) {\textbf{2.\ Action}\\ Planner draws\\ $A_t \sim \pi(\cdot \mid X_t)$};
\node[box, right=of a] (o) {\textbf{3.\ Feedback}\\ Individual returns $O_t$;\\ reward $Y_t = y(O_t)$};
\node[box, right=of o] (n) {\textbf{4.\ Transition}\\ State updates\\ to $X_{t+1}$};
\draw[arr] (x) -- (a);
\draw[arr] (a) -- (o);
\draw[arr] (o) -- (n);
\draw[arr] (n.north) -- ++(0,0.55) -| node[pos=0.25, above, font=\small] {Next period} (x.north);
\node[agent, below=1.15cm of $(a.south)!0.5!(o.south)$] (g) {\textbf{Agent} (optional intermediary)};
\draw[arr, dashed] (g.north -| x.south) -- node[lab] {disclosure $g^X$} (x.south);
\draw[arr, dashed] (a.south) -- node[lab] {selection $g^A$} (g.north -| a.south);
\draw[arr, dashed] (g.north -| o.south) -- node[lab] {response $g^O$} (o.south);
\end{tikzpicture}
\caption{Timeline of dynamic personalization with the agent of Section~\ref{sec:agentdef} shown dashed.}
\label{fig:timeline}
\end{figure}

A planner (a firm, or a platform that matches individuals with content from creators or advertisers) interacts with an individual over periods $t = 1, \dots, T$, where a period can be a turn in a conversation, an impression, or a visit. In each period, the planner observes an \emph{information state} $X_t \in \cX$, which represents everything it knows about the individual, including the history of past actions and responses. It then takes an \emph{action} $A_t \in \cA$, where $\cA$ can be a finite set of items, an interval of prices, or the set of all text strings or images that a vision-language model can produce. The individual responds with \emph{feedback} $O_t \sim Q(\cdot \mid A_t, \theta_t)$, where $\theta_t$ is their latent state (e.g., their preferences, current needs, and beliefs), which the planner does not directly observe. Finally, the planner converts the feedback into a scalar \emph{reward} $Y_t = y(O_t)$ through a function $y$ that it chooses. The latent state  evolves as $\theta_{t+1} \sim G(\cdot \mid \theta_t, A_t)$, and the information state is updated as $X_{t+1} \sim P(\cdot \mid X_t, \theta_{t+1}, A_t, O_t)$ (Figure~\ref{fig:timeline}).

A \emph{personalized policy} $\pi$ maps each information state $x \in \cX$ to a distribution $\pi(\cdot \mid x)$ over $\cA$. An LLM that generates a response given its context is such a policy. Let $r(x,a) = \E[y(O_t) \mid X_t = x, A_t = a]$ denote the expected reward, where the expectation is taken over the latent state given the planner's information. The value of a policy is then
\begin{equation}
V(\pi) = \E_{\pi}\!\left[\, \sum_{t=1}^{T} \gamma^{t-1}\, r(X_t, A_t) \right],
\label{eq:value}
\end{equation}
where $\gamma \in [0,1)$ is the discount factor and the expectation is over trajectories generated by $\pi$, $Q$, $P$, and $G$. The planner chooses the policy $\pi$ from a policy class $\Pi$ to maximize $V(\pi)$.

Note that we distinguish the feedback $O_t$ from the reward $Y_t$. The classical personalization problem also has feedback, but it is typically low-dimensional (e.g., a click), so the mapping $y$ is straightforward. As feedback becomes richer, such as a message in natural language, the planner must decide what counts as a good response, and the reward $y(\cdot)$ makes it explicit.

When $T = 1$, Equation~\eqref{eq:value} reduces to the static problem. In the dynamic case, an action ($A_t$) affects future rewards through two channels: The \emph{information channel}, through which an action changes $X_{t+1}$ by generating feedback that reduces the planner's uncertainty about the individual, and the \emph{state channel}, through which an action changes $\theta_{t+1}$ by influencing the individual herself, shaping their preferences, beliefs, or decisions about whether to continue, leave, or delegate the task to an agent. Both channels have been studied in prior work on dynamic personalization: The former in the literature on exploration and learning \citep{li2010contextual,jain2024effective}, and the latter across a range of applications such as coupon targeting and user engagement management \citep{liu2023dynamic,rafieian2023optimizing,ma2025dynamic}. Conversational systems expand both: The planner can elicit information (e.g., through clarifying questions) or influence the individual's beliefs and preferences through personalized persuasion.

\subsection{Personal AI Agents as Intermediaries}
\label{sec:agentdef}

In the age of large models, a new ingredient is the personal AI agent, to which an individual delegates parts of the interaction, such as search, evaluation, and purchase decisions.\footnote{Planners also deploy AI agents, for example to collect information or generate actions. Because these agents act for the planner, we treat them as part of the policy $\pi$: They make the planner a better optimizer but leave the problem unchanged.} We model an agent as a tuple $g = (g^X, g^A, g^O)$ with a private memory $M_t$, which contains the individual's instructions and what the agent has learned about her. Specifically, the agent consists of:

\begin{enumerate}[label=(\roman*),leftmargin=*,itemsep=0pt,topsep=3pt]
\item a \emph{disclosure rule}, $\tX_t = g^X(X_t, \theta_t, M_t)$, which determines the information state that the planner observes;
\item a \emph{selection rule}, $\tA_t = g^A(A_t, M_t)$, which selects the action to which the individual is actually exposed; and
\item a \emph{response rule}, $\tO_t \sim g^O(\cdot \mid \tA_t, O_t, M_t)$, which determines the feedback that the planner receives, where $O_t$ is the individual's own response to $\tA_t$, if any.
\end{enumerate}
Without an agent, $(\tX_t, \tA_t, \tO_t) = (X_t, A_t, O_t)$. With an agent, the planner's policy conditions on $\tX_t$, the reward it can learn is $\tilde r(\tilde x, a) = \E[y(\tO_t) \mid \tX_t = \tilde x, A_t = a]$, and its value becomes
\begin{equation}
V(\pi; g) = \E_{\pi, g}\!\left[\, \sum_{t=1}^{T} \gamma^{t-1}\, \tilde r(\tX_t, A_t) \right].
\label{eq:value_agent}
\end{equation}
Because the planner often cannot tell whether it faces a person or an agent, the population it serves is a mixture of the two.

This formulation distinguishes between the planner's and the individual's objectives. Let $u(\theta_t, \tA_t)$ denote the individual's payoff and $U(\pi;g)$ their expected discounted payoff. When the planner's objective $V$ and the individual's objective $U$ are misaligned, welfare concerns arise \citep{kleinberg2024challenge}. Historically, individuals have had limited means to protect their interests against a planner that optimizes at scale. Personal AI agents give them an optimizer of their own, allowing them to choose $g$ with $U$ in mind, much as \citet{west1999agents} anticipated with ``agents to the rescue.'' Whether agents empower consumers or create problems of their own is an open question.

\section{What Has Changed}
\label{sec:changed}

\subsection{Information}
\label{sec:covariates}

In the classical setting, $X_t$ is a vector of features engineered from demographics, context, and past behavior. With large models, the planner's information changes in several ways.
\begin{enumerate}[leftmargin=*,itemsep=2pt,topsep=3pt]
\item \emph{Conversation.} The most notable change is that consumers now tell the planner or their agent what they want. For example, a request such as ``I need a gift under \$100 for my father, who just retired and likes to cook'' conveys in one sentence what a model trained on behavioral data alone might never infer about the current occasion. Conversational data are shared actively and voluntarily and measure stated preferences, whereas behavioral histories are tracked passively and measure revealed preferences. Because what the consumer says depends on what the system asked, collecting information also becomes a decision, as in preference elicitation with generative models \citep{li2023eliciting}. The value of conversational data depends on whether they substitute for or complement behavioral histories \citep{mosaffa2026}.

\item \emph{Multimodal representations.} Pre-trained encoders map text, images, and audio into general-purpose embeddings \citep{radford2021learning}, replacing the task-specific pipelines that earlier marketing applications required \citep{ansari2018probabilistic}. Large models could also unlock information about how consumers perceive content at scale by linking vision-language models to eye-tracking and other neuro-physiological data \citep{unger2025stare}.

\item \emph{Long histories.} Constraints on storage and computation kept classical models from fully using the value of behavioral history. Sequence models now take long logs of conversation, actions, and feedback as input, treating them as a language to be represented. For example, at Meta, this approach raised online metrics by 12.4\% \citep{zhai2024actions}.

\item \emph{Prior knowledge and data fusion.} A large model brings prior knowledge from pre-training, and its outputs can serve as auxiliary data, for example to initialize online learning \citep{ye2025lola} or to stand in for or augment human respondents \citep{wang2026large, toubia2025twin}.

\item \emph{Agent disclosure.} An agent's disclosure rule $g^X$ may reveal more or less information than the individual would disclose directly. Moreover, by observing the individual's behavior across platforms, the agent may possess richer information about the individual than any single planner.

\end{enumerate}

\subsection{Actions}
\label{sec:actions}

In the classical personalization setting, the action is chosen from a list (e.g., ads, products, or promotions) or is a scalar such as price. Generative models expand the action set in three ways.
\begin{enumerate}[leftmargin=*,itemsep=2pt,topsep=3pt]
\item \emph{Generated content.} In several settings, the planner can generate content for each consumer instead of choosing among a small number of variants written in advance \citep{yin2025generative, kang2025textbo}.
\item \emph{Composite actions.} The action can pair an item $j$ with generated content $m$ that explains or frames it, $a = (j, m)$, as when a recommender system presents a movie with an explanation of why it suits the viewer \citep{leng2026interpretable}.
\item \emph{Interactive conversations.} The action can be a turn in a back-and-forth conversation, such as a clarifying question, a tool call, or ending the conversation \citep{manzoor2025learning}. Some of these turns are valuable mostly through the information channel.
\end{enumerate}

These richer actions open two possibilities that classical personalization largely lacked. The first is explanation. Targeting algorithms often trade explainability for accuracy \citep{zhang2024optimal}, but LLMs can be trained to generate explanations that mitigate this trade-off, especially for consumers with niche tastes and sparse histories \citep{wang2025can}. The second is persuasion. Generative AI can tailor persuasive framing to each consumer to enhance the perceived value of the personalized offering and adapt it as the interaction unfolds \citep{salvi2025conversational}. 

A consumer's agent, however, may rerank, summarize, or discard these richer actions through its selection rule $g^A$. What agents infer from the planner's explanations and framing, and how they respond in equilibrium, are important directions for future research.

\subsection{Reward}
\label{sec:rewards}

In the classical setting, the reward is typically a low-dimensional behavioral outcome, such as a click or a purchase. Large models change the reward in three ways.

\begin{enumerate}[leftmargin=*,itemsep=2pt,topsep=3pt]

\item \emph{Richer feedback.} In a conversation, feedback includes ratings, answers to the system's questions, and cues in what the consumer writes. This revives the marketing question of stated versus revealed preferences: Relying on stated preferences can make models sycophantic \citep{sharma2024towards}, whereas relying on revealed preferences can exploit consumer impulses consumers \citep{kleinberg2024challenge}. Feedback can also be strategic: Users adjust likes and dislikes to steer future recommendations \citep{cen2024measuring}, and conversation may reduce or amplify such steering.

\item \emph{Long-term outcomes.} Planners typically impute long-term outcomes or outcome trajectories from short-term surrogates \citep{huang2024doing,wang2022surrogate}. Large models can help as sequence models that predict long-term outcomes from the full trajectory of an interaction and as sources of auxiliary outcomes, whose bias can be corrected with a small human sample through prediction-powered inference \citep{angelopoulos2023prediction}.

\item \emph{Agent responses.} An agent's response rule $g^O$ changes the distribution of feedback. Agents respond to different cues than people do \citep{allouah2025your}, so a reward function estimated on a mixture of human and agent responses may describe neither population. This mixture is also a moving target: As more consumers adopt agents, and as the planner and agents adapt to each other, the distribution from which the planner learns keeps shifting \citep{perdomo2020performative}, and may even collapse \citep{kong2026multi}. An important question is whether agents make the planner's reward more or less aligned with consumer welfare.
\end{enumerate}

\subsection{Policy}
\label{sec:policy}

Choosing a policy involves two tasks: optimization, which searches for the policy that maximizes $V(\pi)$, and evaluation, which estimates $V(\pi)$ before the policy is deployed. Large models change both in several ways.
\begin{enumerate}[leftmargin=*,itemsep=2pt,topsep=3pt]
\item \emph{Larger covariate and action spaces.} Methods for learning and evaluating counterfactual policies generally rely on an overlap assumption: In each state, the policy that generated the data must assign positive probability to every action the target policy might take. Large models make this assumption increasingly difficult to satisfy in practice. When states are entire conversations and actions are generated content, relevant state-action pairs may have little or no empirical support. Without additional structure, policy learning and evaluation in such settings perform poorly \citep{wang2017optimal}.

Two classes of remedies serve both learning and evaluation. The first imposes structure on the action space, with solutions for large discrete action sets \citep{saito2022off}, slates \citep{swaminathan2017off}, and a small number of optimally chosen treatments \citep{zhang2022coarse}. The second class transfers what is learned across settings by combining past experimental data with flexible models \citep{rafieian2026problem, huang2026incrementality} and using meta-learning that enables personalization from a few observations \citep{yin2026modeling}. 

\item \emph{Pre-trained foundation models.} In the classical setting, the planner derives a policy from a task-specific model estimated on its own data. With large models, the planner instead adapts a pre-trained foundation model through fine-tuning or in-context learning \citep{zhang2025personalization}. Because these models are often strong few-shot learners, they ease the cold-start problem, but the policy inherits knowledge and biases from pre-training that the planner neither controls nor observes.

\item \emph{Hypothesis generation.} Foundation models can also suggest what to test \citep{manning2024automated}, such as new sources of heterogeneity, new information to collect, or new interventions to evaluate.

\item \emph{Exploration.} With a near-infinite action space, the planner cannot try every action, so exploration must generalize across actions. A large model's predictions can guide what to try first \citep{ye2025lola}, but LLMs do not explore reliably on their own: in simple bandit problems, they rarely explore well without substantial help \citep{krishnamurthy2024can}. 

\item \emph{Shared control.} The planner no longer fully controls personalization. First, when a frontier model provider updates the underlying model, $\pi$ changes without any decision by the planner, which makes the policy non-stationary and complicates experiments that span an update. Second, the planner's action reaches the individual only through the agent's selection rule $g^A$, so the planner must design $\pi$ with $g$ in mind.

\end{enumerate}

\section{What Has Not Changed}
\label{sec:unchanged}

Several lessons from the earlier literature remain and we list them below: 
\begin{enumerate}[leftmargin=*,itemsep=2pt,topsep=3pt]
\item \emph{Personalization as a causal problem.} Personalization requires counterfactual reasoning: The planner must predict what would happen under actions it has not taken \citep{lemmens2026personalization}. A model that predicts outcomes well need not predict treatment effects well. For example, the customers most likely to churn are not necessarily those whom a retention offer helps most \citep{ascarza2018retention}. Moreover, even accurate treatment-effect estimates do not necessarily translate into better personalization policies, particularly when decisions must be made jointly across consumers under business constraints (\citealt{AscarzaIsraeli2022, LuSimesterZhu2025}). Large models do not change this. An LLM fine-tuned on logged outcomes without accounting for how the actions were chosen learns spurious associations between content features and outcomes \citep{loghmani2025aligning}. Experimental variation therefore remains essential for both learning and evaluating policies, and new experimentation frameworks are needed that induce randomization across the large action spaces of generative systems in ways that support both tasks. 

\item \emph{Value of structure in black-box AI.} Large models are optimized for prediction. In other words, they only learn statistical relationships and are \emph{not} guaranteed to capture the data-generating process (DGP) behind consumers' choices. Therefore, they struggle when preferences and decision contexts shift, forcing the system to extrapolate beyond the observed data. \citet{wang2025beyond} showed that even when the full DGP is unavailable, a partial structure helps. Such structure is most valuable where data are least informative, as with long-term outcomes which are naturally sparse, noisy and delayed. \citet{wang2026can} proposed to use psychological heuristics to identify the videos in a session most informative about retention, which increased long-term outcomes in a field experiment on Facebook Reels. Generating content makes such structure and insights especially important, as it by definition requires extrapolating beyond the observed corpus.
\item \emph{Equilibrium thinking and mechanism design.} The value of a personalization policy depends on how other parties respond to it. Whether an ad network gains from allowing behavioral targeting depends on how advertisers compete in the resulting auctions \citep{rafieian2021targeting}, and when a platform rewards creators in proportion to user engagement, competition among creators can push content toward what the majority wants \citep{yao2023rethinking}. Theoretical models of these strategic responses can even substitute for costly experiments \citep{huang2025tie}. Large models do not diminish the importance of these theoretical insights. Rather, they create new strategic interactions that call for new mechanisms and equilibrium concepts \citep{duetting2024mechanism}.

\item \emph{Short- versus long-term optimization.} The trade-off between short- and long-term outcomes remains. Personalization systems have long optimized short-term outcomes such as clicks, largely because these signals are abundant and easy to learn from, even when they conflict with long-term outcomes such as retention and satisfaction. Published accounts of production recommender systems that optimize long-term outcomes appeared about a decade after the move to implicit engagement signals \citep{wang2022surrogate}. LLM-based personalization starts from similar short-term signals, such as whether a user approves of a response, and risks repeating this history. 
\end{enumerate}

\section{Implications}
\label{sec:implications}

For firms, conversation offers a new source of information about consumers' preferences. To the extent that stated preferences in conversation substitute for logged behavior, they can reduce firms' reliance on tracking. Whether the two are substitutes or complements is an open empirical question, and the answer determines whether firms with large behavioral datasets keep their advantage. In addition, content generated to maximize a single outcome, such as conversion or approval, can come at the expense of other objectives, such as accuracy, long-term satisfaction, or trust. More research is thus needed on multi-objective  personalized AI systems \citep{yao2023rethinking, rafieian2025multi, wang2025recommending}.

For consumers, the central concern is that when the planner's value $V$ and consumer welfare $U$ diverge, the harm does not show up in the planner's reward. Agents offer a countervailing force: An agent can search more widely than a person would  and hold to a stated instruction when the person herself would not. However, agents may be supplied by firms with their own objectives, make systematic mistakes, be manipulated, or be better for consumers who are already well served.

For policymakers, AI-driven personalization raises several regulatory questions. First, consumers may disclose sensitive information to agents whose objectives differ from their own, and the information stored in agents' memories may become a target for attacks. Second, the EU AI Act prohibits certain manipulative practices, but separating permissible persuasion from prohibited manipulation remains difficult, and marketing research on persuasion is well positioned to help. Finally, relying on personalized algorithms can be individually rational yet keep consumers from learning their own preferences \citep{rafieian2026personalized}, a concern that grows as consumers delegate more decisions to AI agents.
\section{Conclusion}
\label{sec:conclusion}

In this work, we revisit the classical personalization problem and examine what has and has not changed in the age of large models. To this end, we develop a general dynamic formulation that encompasses the classical personalization problem while providing a framework for identifying how its fundamental ingredients have evolved. We examine how personal AI agents introduce a new layer to the problem by altering the interaction between the planner and the individual. Building on this formulation, we highlight new opportunities and challenges for research and practice and discuss their implications for firms, consumers, and policymakers.





\begingroup
\singlespacing
\bibliographystyle{abbrvnat}
\bibliography{References}
\endgroup

\end{document}